\documentclass[10pt,twocolumn,letterpaper]{article}

\usepackage[pagenumbers]{cvpr} % To force page numbers, e.g. for an arXiv version

\definecolor{cvprblue}{rgb}{0.21,0.49,0.74}
\usepackage[breaklinks,colorlinks,allcolors=cvprblue]{hyperref}

\def\confName{CVPR}
\def\confYear{2027}

\title{Learning to Correct Attention Output for Key-Value Cache Merging}

\author{
Yiping Ji$^{1,2}$
\qquad
Jiahao Zhang$^{1}$
\qquad
Anton van den Hengel$^{1,2}$
\qquad
Stephen Gould$^{1,3}$
\\[0.6em]
$^{1}$Metacognition AI
\qquad
$^{2}$AIML, Adelaide University
\qquad
$^{3}$Australian National University
}

\begin{document}
\maketitle
\begin{abstract}
Merging multiple similar tokens of the key-value (KV) cache into a single slot reduces the memory requirements of large language models and their multimodal counterparts (MLLMs). However, a merged slot represents many tokens, and naively scoring it by its mean key and returning its mean value changes the attention output of the model. Previous work derives exact closed-form corrections of the score and the value when two tokens are merged, but these corrections degrade as more tokens are merged. Starting from these corrections, we improve prior work to better handle multi-token merges. For the score, a small network in each layer adds a learned residual to the closed form, computed from the query, low-order statistics of merged tokens, and a latent code representing the slot's keys. For the value, a slot returns the mean over merged values plus a correction term. This term is a function of the value--key covariance matrix, which is too large to store, and we propose a memory-efficient low-rank approximation of it that a slot can store and update as tokens are merged. On two MLLMs and three long-video question-answering benchmarks, our method is more accurate than every merging and eviction baseline when the cache is reduced to 10\% of its size. We further show its effectiveness on LLM benchmarks. Project page: \url{https://metacognitionai.github.io/kv-merge-correction/}
\end{abstract}
\section{Introduction}
\label{sec:intro}

\begin{figure*}[t]
\centering
\includegraphics[width=\linewidth]{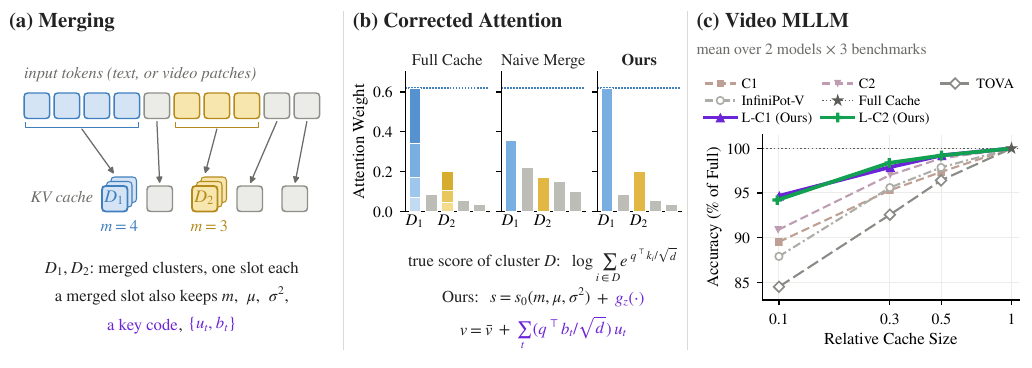}
\caption{Overview. (a) As the input is read, similar tokens are merged into one slot of the KV cache. A merged slot
keeps the number of its tokens and the mean and variance of their key norms; our methods add a code of the keys and
the factors $\{u_t, b_t\}$ (purple). (b) An illustration on a synthetic example: the attention weights of one query
on two merged clusters, $D_1$ and $D_2$, and three single tokens. Scoring a slot by its mean key (naive merge)
changes the weights of the full, unmerged cache, and the corrected score recovers them; the bars under Ours use the
closed-form score $s_0$ without the learned residual. (c) Accuracy relative to the unmerged cache on video question
answering, averaged over two MLLMs and three benchmarks (Sec.~\ref{sec:exp_mllm}).}
\label{fig:overview}
\end{figure*}

The key-value (KV) cache in large language models (LLMs) and multimodal LLMs (MLLMs) stores the keys and values of every previous token, per layer and attention head, so that later tokens can attend to them without recomputing them. Its size is linear in the context, and for long documents, multi-turn agents, and video, where every frame adds hundreds of tokens that largely repeat the previous frame, the KV cache becomes the dominant memory cost of inference. A large body of work aims to manage the size of KV cache, which can be divided into two broad families. Eviction methods~\cite{Zhang:NeurIPS2023,Oren:EMNLP2024,Li:NeurIPS2024:snapkv} drop tokens that have received little attention and never revisits them, while merging methods~\cite{Tian:AAAI2026:keepkv,Zhang:ICML2024:cam} fold similar tokens into a single KV slot and return an average. However, averaged keys and values that are fixed at merge time for a specific query do not tell the full story when the query changes. At high compression (multi-token merges), approximating the merged entries by their means results in significant errors in the attention output. What a slot should store and compute for a later query is therefore the central question of merging.

Prior work~\cite{anonymous2026a} wrote the contribution of a merged cluster to attention in closed form rather than as a heuristic. Correcting a merge is therefore not a matter of inventing an ad hoc term but of choosing a surrogate distribution for the merged samples, and every choice gives a closed-form correction. The two-atom corrections proposed in the paper are exact for pairwise merges only since two moments determine a two-point distribution but cannot model the distribution once more than two tokens are merged. Yet pairwise merging can at most halve the size of the cache. Any stronger compression needs slots that have absorbed more tokens. This raises up a question: How can we be more accurate when more tokens are merged?

In this paper we learn a residual on top of the closed-form score correction, and for the value we return the mean value of a slot plus a correction term that is derived from high-dimension second-order statistics. The residual is affine in the query, and its weights are predicted in each layer by a small network from the slot's statistics and a compact code of the keys that the slot has absorbed (Fig.~\ref{fig:overview}a). It is zero before training, so the method starts from the closed-form correction. Prior work~\cite{anonymous2026a} derived the correction term of the value but did not use it, because it needs a matrix of statistics that is too large to store; we propose a low-rank form of it that is memory efficient and fits in a slot. Everything a slot stores is updated as tokens are merged, and the networks are trained to match the attention output of the unmerged cache, with the base model frozen.

We evaluate on two video MLLMs, LLaVA-OneVision-7B~\cite{llavaonevision} and Qwen3-VL-8B~\cite{qwen3vl}, on three long-video question-answering benchmarks, LongVideoBench~\cite{longvideobench}, MLVU~\cite{mlvu} and Video-MME~\cite{videomme}. We also evaluate on two LLMs, Llama-3.1-8B-Instruct~\cite{llama3} and Qwen3-8B~\cite{qwen3}, on three benchmarks, LongBench~\cite{longbench}, LongHealth~\cite{longhealth} and MATH-500~\cite{mathdataset}. With a tenth of the cache, counting everything a slot stores, our method is more accurate than existing merging and eviction methods on every MLLM and benchmark, and we also show its effectiveness on LLM benchmarks. We make the following contributions:
\begin{itemize}[leftmargin=*, itemsep=2pt, topsep=3pt]
\item We employ a small neural network to learn a residual on top of the closed-form score, for accurate score approximation in merged slots ($m > 2$).
\item We use a low-rank approximation of the value--key covariance matrix to apply the value correction of prior work~\cite{anonymous2026a} to large slots without storing the full matrix.
\item We show that our method lowers the error of the attention output by up to 35\% relative to the best closed-form correction when many tokens are merged (Fig.~\ref{fig:output_error}). With a tenth of the cache, it keeps on average 94.7\% of the full-cache accuracy on video benchmarks, against 90.9\% for the second-best method (Fig.~\ref{fig:overview}c).
\end{itemize}

\section{Related Work}
\label{sec:formatting}
\paragraph{Eviction.}
Most methods bound the KV cache by discarding entries. H2O~\cite{Zhang:NeurIPS2023} keeps the tokens with the largest accumulated attention, StreamingLLM~\cite{Xiao:ICLR2024} keeps the initial sink tokens and a recent window, SnapKV~\cite{Li:NeurIPS2024:snapkv} selects tokens per layer from the attention of the prompt's last window, TOVA~\cite{Oren:EMNLP2024} drops the token the current query attends to least, and KVzip~\cite{Kim:NeurIPS2025:kvzip} scores entries without a query by how well they reconstruct the context. Recent work scores entries by their effect on the output rather than by attention~\cite{Feng:arXiv2026:criticalkv,Goel:arXiv2025:caote}. For video LLMs the same idea is applied to visual tokens while the frames are encoded: InfiniPot-V~\cite{infinipotv} and StreamMem~\cite{streammem} keep a bounded cache by dropping redundant or unattended tokens, and ReKV~\cite{rekv} moves the cache off the GPU and retrieves from it once the question is known. All of these decide which entries survive; a token that is evicted cannot contribute to any later query.

\paragraph{Merging.}
Merging replaces a group of entries by one summary, so every token leaves a trace. Prior work differs in which entries are grouped and how their average is weighted: by key cosine similarity~\cite{Wang:arXiv2024:merge}, by folding evicted entries into retained ones~\cite{Zhang:ICML2024:cam,Wan:ICLR2025:d2o}, on values only~\cite{Yuan:ICASSP2025:weightedkv}, within semantic chunks~\cite{Wu:arXiv2026:semanticache}, or by online key clustering~\cite{Zandieh:arXiv2024:subgen}. GRKV~\cite{Peng:arXiv2026:grkv} fits the merge weights so that the compressed attention output matches the full one, and DMC~\cite{Nawrot:ICML2024} and Still~\cite{ONeill:arXiv2026:still} learn the compression itself. In vision, ToMe~\cite{Bolya:ICLR2023} and its successors for image and MLLMs~\cite{fastv,visionzip} merge or prune visual tokens before or inside the language model, where one token then stands for its group in every layer. In all of these the summary is fixed when the merge is made, so it cannot adapt to a query that arrives later. We keep a standard key-similarity criterion and change what a merged slot computes.

\paragraph{Correcting attention after merging.}
A merged entry that is scored as a single token under-counts the tokens it represents. KeepKV~\cite{Tian:AAAI2026:keepkv} adds a count term to the logit of a merged entry, SelKV~\cite{Bouyahiaoui:arXiv2026:selkv} replaces the count by an attention ratio estimated at prefill, and ResKV~\cite{Zhan:arXiv2026:reskv} restores the attention mass of evicted entries with residual entries. The work closest to ours~\cite{anonymous2026a} shows that the exact score of a merged cluster is the cumulant generating function of its key distribution and its exact value the mean value under that distribution tilted by the query, so that every correction is a choice of surrogate distribution; its two-atom surrogates are exact for two-token merges under every query. These corrections are fixed functions of a few stored moments, and beyond pairs no such function is exact. We start from the closed form and learn to approximate more accurately.
\section{Preliminaries}
\label{sec:prelim}

\paragraph{Attention over a merged cache.}
Consider one attention head in one layer. Its KV cache holds a key and a value, $k_i, v_i \in \mathbb{R}^d$, for
each of the $n$ tokens processed so far. For a new query $q$, scaled dot-product attention computes the logits
$\ell_i = q^\top k_i / \sqrt{d}$ and returns $y = \sum_{i=1}^{n} a_i v_i$ with
$a = \operatorname{softmax}(\ell_1, \ldots, \ell_n)$.

Suppose a set $\mathcal{C}$ of $m$ of these tokens is replaced by a single cache entry, which we call a
\emph{slot}. The output $y$ is unchanged, for every query, if the slot enters the softmax with the score
$s^\star(q)$ and returns the value $v^\star(q)$~\cite{anonymous2026a}, where
\begin{align}
s^\star(q) &= \log \sum_{i \in \mathcal{C}} e^{\ell_i},
\label{eq:exact_score} \\
v^\star(q) &= \sum_{i \in \mathcal{C}} e^{\ell_i - s^\star(q)}\, v_i .
\label{eq:exact_value}
\end{align}
Both quantities depend on the query and on every member of $\mathcal{C}$, but the members are no longer in the cache. A merging
method is therefore defined by what a slot stores and by how it approximates $s^\star$ and $v^\star$ from what
is stored. It is standard to use cosine similarity to decide which tokens share a slot: two entries merge when the cosine
similarity of their keys is at least a threshold $\tau$, and lowering $\tau$ shrinks the cache. Slots grow as the sequence is encoded, so everything a slot stores must be computable from the counts and stored statistics of
the parts being merged.

\paragraph{Closed-form corrections.}
Writing $\mathbb{E}$ for the average over the members of a slot, Eq.~\eqref{eq:exact_score} reads $s^\star(q) =
\log m + \log \mathbb{E}[e^{\ell}]$. Replacing the members' logit distribution by a surrogate with two atoms
gives a score and a value in closed form~\cite{anonymous2026a}. We use two of these corrections, variants 4 and 6
of~\cite{anonymous2026a}, which we refer to as C1 and C2 (correction 1 and correction 2), both as training-free baselines and as the starting point of our method. Both store the
count $m$, the mean value $\mu_v = \mathbb{E}[v]$, and the mean $\mu_r$ and variance $\sigma_r^2$ of the
members' key norms $r_i = \|k_i\|$. Let $\hat{k}$ be the unit direction of the slot's stored key and $\zeta =
q^\top \hat{k} / \sqrt{d}$ the logit of that direction.

\emph{C1} treats the keys of a slot as aligned, $k_i = r_i \hat{k}$, so that $\ell_i = r_i \zeta$, and places
two atoms of equal mass at the norms $\mu_r \pm \sigma_r$:
\begin{align}
s(q) &= \log m + \mu_r \zeta + \log\cosh(\sigma_r \zeta),
\label{eq:k2_score} \\
v(q) &= \mu_v + \frac{\tanh(\sigma_r \zeta)}{\sigma_r}\, \big(\Phi - \mu_r \mu_v\big),
\label{eq:k2_value}
\end{align}
where $\Phi = \mathbb{E}[r v]$ is a third $d$-vector kept in the slot. The stored key is $\mu_r \hat{k}$.

\emph{C2} drops the alignment assumption and places the two atoms on the logits themselves. It stores the
mean key $\bar{k} = \mathbb{E}[k]$, so the mean logit $\bar{z} = q^\top \bar{k} / \sqrt{d}$ is available exactly,
and its score is
\begin{align}
s(q) &= \log m + \bar{z} + \log\cosh(\tilde{x}),
\label{eq:k4_score} \\
\tilde{x}^2 &= \sigma_r^2 \zeta^2 + \frac{\operatorname{tr}\Sigma_{kk}}{d - 1}\, \|q_\perp\|^2 ,
\label{eq:k4_x}
\end{align}
where $\tilde{x}^2$ estimates the variance of the members' logits. Here $\operatorname{tr}\Sigma_{kk} =
\sigma_r^2 + \mu_r^2 - \|\bar{k}\|^2$ is the total variance of the slot's keys, which needs no further storage,
and $\|q_\perp\|^2 = \|q\|^2 / d - \zeta^2$ is the energy of the query orthogonal to the slot's direction. The
value of C2 is the mean $\mu_v$ for every query.

% Method names: change them here.
\providecommand{\LKtwo}{L-C1}
\providecommand{\LKfour}{L-C2}

\section{Method}
\label{sec:method}

The corrections of Sec.~\ref{sec:prelim} describe the logits of a slot by two atoms. Once a slot has absorbed many
tokens, two moments no longer determine its logits, and no fixed formula of the stored statistics recovers
$s^\star$ and $v^\star$. We keep the closed forms and extend each side by what a slot can afford to store (Fig.~\ref{fig:overview}). For the
score, we learn a residual on top of the closed-form score, which reads the slot's statistics and a small learned
code of its keys (Sec.~\ref{sec:method_score}). For the value, we add the first-order term of $v^\star$ in closed
form, from a rank-4 factorisation of the slot's value--key covariance; nothing on the value side is learned
(Sec.~\ref{sec:method_value}). This gives two methods, \LKtwo{} and \LKfour{}, which differ only in the closed-form
score they start from.

\subsection{Learned score correction}
\label{sec:method_score}

\paragraph{Slot code.}
A merged slot stores what C2 stores, $m$, $\bar{k}$, $\mu_v$, $\mu_r$ and $\sigma_r^2$, and in addition a code
\begin{equation}
c = \mathbb{E}\big[\phi(k_i)\big] \in \mathbb{R}^{24},
\label{eq:code}
\end{equation}
the average over its members of an encoder $\phi$ applied to each key. Like the mean key, the code of a merged
slot is the count-weighted mean of the codes of its parts, so it is maintained without access to the members. The
code depends on the keys only.

\paragraph{Residual score correction}
The score of a merged slot is
\begin{equation}
s(q) = s_0(q) + \frac{1}{\sqrt{d}}\, w^\top q + \beta, \qquad (w, \beta) = g\big([\, f,\, c \,]\big),
\label{eq:score}
\end{equation}
where $s_0$ is a closed-form score, $f \in \mathbb{R}^4$ collects scalar statistics of the slot, and $g$ is an MLP
that outputs a vector $w \in \mathbb{R}^d$ and a scalar $\beta$. The learned residual is affine in the query, and
its weights depend on the slot alone: $w$ and $\beta$ are computed once for a slot after each merge pass, from what
the slot stores, and scoring the slot for a query then costs one more inner product. \LKtwo{} takes the score of
C1, Eq.~\eqref{eq:k2_score}, as $s_0$, evaluated on the direction of the mean key,
$\hat{k} = \bar{k} / \|\bar{k}\|$; \LKfour{} takes the score of C2, Eq.~\eqref{eq:k4_score}. The last layer of
$g$ is initialised to zero, so that $s = s_0$ before training. Unmerged tokens keep their exact logits.

\paragraph{Networks.}
Both networks are small MLPs with two hidden layers of width 128 and GELU activations. The encoder $\phi$ maps a
key in $\mathbb{R}^d$ to $\mathbb{R}^{24}$, and the head $g$ maps its 28 inputs, the 4 statistics and the
24-dimensional code, to the $d + 1$ numbers of $w$ and $\beta$; $w$ is multiplied by a fixed scale, the root mean
square of the keys of the layer. Each layer of the MLLM has its own $\phi$ and $g$, shared by its heads.

\paragraph{Features.}
The statistics $f$ are computed from what the slot stores: $\log m$, $\sigma_r / \mu_r$, $\|\bar{k}\| / \mu_r$ and
$\sqrt{\operatorname{tr}\Sigma_{kk}} / \mu_r$.

\subsection{Value correction}
\label{sec:method_value}

Let $\delta_i = \ell_i - \bar{z}$ be the deviation of a member's logit from the mean logit of its slot.
Eq.~\eqref{eq:exact_value} reads $v^\star(q) = \mathbb{E}[e^{\delta} v] / \mathbb{E}[e^{\delta}]$, and since
$\mathbb{E}[\delta] = 0$, its expansion to first order in $\delta$ is~\cite{anonymous2026a}
\begin{equation}
v^\star(q) \approx \mu_v + \mathbb{E}\big[\delta\, (v - \mu_v)\big] = \mu_v + \frac{1}{\sqrt{d}}\, \Sigma_{vk}\, q ,
\label{eq:first_order}
\end{equation}
where $\Sigma_{vk} = \mathbb{E}\big[(v - \mu_v)(k - \bar{k})^\top\big] \in \mathbb{R}^{d \times d}$ is the
value--key covariance of the slot. C2 keeps only the first term. C1 keeps the second under its alignment
assumption: with $k_i = r_i \hat{k}$ the covariance has rank one, $\Sigma_{vk} = (\Phi - \mu_r \mu_v)\, \hat{k}^\top$,
and Eq.~\eqref{eq:k2_value} agrees with Eq.~\eqref{eq:first_order} to first order in $\zeta$.

A full $\Sigma_{vk}$ is too large to store, which is why C2 returns $\mu_v$~\cite{anonymous2026a}. We keep its truncated SVD of rank 4 as two vectors per factor,
$\Sigma_{vk} \approx \sum_{t=1}^{4} u_t b_t^\top$ with $u_t, b_t \in \mathbb{R}^d$: $b_t$ is a right singular
vector, a unit direction in key space on which the query is projected, and $u_t$ is the left singular vector
scaled by its singular value, the change of the value along that direction. We return
\begin{equation}
v(q) = \mu_v + \frac{1}{\sqrt{d}} \sum_{t=1}^{4} \big(b_t^\top q\big)\, u_t .
\label{eq:value}
\end{equation}
\LKtwo{} and \LKfour{} both use this value. Unlike score correction, this has no learned parameters.

\paragraph{Maintaining the factors.}
The members of a slot are not kept, so its factors are updated at every merge. When parts $p$, each with $m_p$
tokens and means $\bar{k}_p$ and $\mu_{v,p}$, merge into a slot of $m = \sum_p m_p$ tokens, the law of total
covariance gives
\begin{equation}
\Sigma_{vk} = \sum_p \frac{m_p}{m} \Big( \Sigma_{vk,p} + (\mu_{v,p} - \mu_v)(\bar{k}_p - \bar{k})^\top \Big),
\label{eq:factor_merge}
\end{equation}
where the first term is the covariance within the parts and the second the covariance between their means. The
update needs only what the parts store, so its cost does not grow with the size of the slot. We replace each
$\Sigma_{vk,p}$ by the part's rank-4 factors and keep the four leading singular directions of the result, computed
with a randomized SVD~\cite{halko2011finding}. In practice, we keep factors only on slots with $m \ge 9$, so that
a smaller part enters Eq.~\eqref{eq:factor_merge} with $\Sigma_{vk,p} = 0$, and apply the correction of
Eq.~\eqref{eq:value} only on slots with $m \ge 17$; smaller slots return $\mu_v$. We did not tune these two
thresholds further. Eq.~\eqref{eq:factor_merge} itself is exact: the stored factors are approximate because the
truncation is repeated at every merge and small parts enter without factors.

\paragraph{Slot size.}
Table~\ref{tab:slot_size} lists what a cache entry stores and its size. A merged slot of \LKtwo{} or \LKfour{}
takes 620 bytes per KV head and layer, against 512 for an unmerged token, and 1,676 once it holds the factors.

\begin{table}[t]
\centering
\small
\setlength{\tabcolsep}{3pt}
\begin{tabular}{@{}lrrrrrr@{}}
\toprule
Entry & $k, v$ & Stat. & $\Phi$ & $c$ & Factors & Total \\
\midrule
Unmerged token & 512 & -- & -- & -- & -- & 512 \\
C1 slot & 512 & 12 & 512 & -- & -- & 1,036 \\
C2 slot & 512 & 12 & -- & -- & -- & 524 \\
\LKtwo{} / \LKfour{} slot & 512 & 12 & -- & 96 & -- & 620 \\
\quad with $m \ge 9$ & 512 & 12 & -- & 96 & 1,056 & 1,676 \\
\bottomrule
\end{tabular}
\caption{Size of a cache entry in bytes, per KV head and layer, at $d = 128$. The key and the value ($k, v$; for a
merged slot, $\bar{k}$ and $\mu_v$) are stored in bf16, $2 \cdot 2d$ bytes. The statistics $m$, $\mu_r$ and
$\sigma_r^2$ (Stat.), $\Phi \in \mathbb{R}^d$ and the code $c \in \mathbb{R}^{24}$ are stored in fp32, 4 bytes a
number. The factors are eight vectors in $\mathbb{R}^d$, stored in int8 with one fp32 scale each, $8\,(d + 4)$
bytes.}
\label{tab:slot_size}
\end{table}

\subsection{Learning objective}
\label{sec:method_train}

Only the score is trained: the encoder $\phi$ and the head $g$ of each layer. The target is the attention output
of the unmerged model, so training uses no answer labels. For a query $q$ of a layer, let $o^\star(q)$ be the
attention output over the original tokens, and $\tilde{o}(q)$ the output when each merged slot is scored by
Eq.~\eqref{eq:score} and returns the value of Eq.~\eqref{eq:value}, with every other token exact. We minimise
\begin{equation}
\mathcal{L} = \mathbb{E}_{q}\, \big\| \tilde{o}(q) - o^\star(q) \big\|^2 .
\label{eq:loss}
\end{equation}
The value correction is in place during training, so $g$ is fitted to the error that remains with it. Each layer
is trained on its own, on activations recorded from the unmerged model.

\section{Experiments}
\label{sec:exp}

\subsection{MLLMs on Video Understandings}
\label{sec:exp_mllm}

\subsubsection{Setup}
\label{sec:exp_setup}

\paragraph{Models and benchmarks.}
We evaluate on two MLLMs, LLaVA-OneVision-7B~\cite{llavaonevision} and Qwen3-VL-8B~\cite{qwen3vl}, and on three
long-video question-answering benchmarks: LongVideoBench~\cite{longvideobench} (validation split, 1,337 questions
on 753 videos), MLVU~\cite{mlvu} (the 2,171 multiple-choice questions of its dev split, on 1,241 videos) and
Video-MME~\cite{videomme} (2,700 questions on 900 videos). No subtitles are used. Frames are sampled at 0.5 fps,
and a video with more than 64 frames keeps 64, taken uniformly. Answers are decoded greedily, and we report
accuracy, the fraction of questions whose answer letter is correct.

\paragraph{Merging.}
Two entries merge when the cosine similarity of their keys is at least a threshold $\tau$. A
merge pass runs after every frame for LLaVA-OneVision-7B and after every two frames for Qwen3-VL-8B, whose visual
tokens each cover two frames. Every visual token takes part, including those of the newest frame. Text tokens are
never merged, and the question comes after the last frame.

\begin{table}[t]
\centering
\small
\setlength{\tabcolsep}{2.8pt}
\begin{tabular}{@{}lcccccc@{}}
\toprule
 & \multicolumn{3}{c}{LLaVA-OneVision-7B} & \multicolumn{3}{c}{Qwen3-VL-8B} \\
\cmidrule(lr){2-4}\cmidrule(l){5-7}
Method & LVB & MLVU & VMME & LVB & MLVU & VMME \\
\midrule
Full cache & 57.6 & 67.5 & 57.4 & 61.8 & 70.8 & 66.3 \\
\midrule
TOVA & 47.6 & 60.0 & 48.8 & 50.6 & 58.8 & 56.6 \\
InfiniPot-V & 51.8 & 61.7 & 53.0 & 50.3 & 60.5 & 57.8 \\
C1 & 51.5 & 60.3 & 52.4 & 55.7 & 62.1 & 59.2 \\
C2 & \textbf{55.2} & 63.0 & 53.3 & 53.1 & 61.2 & 60.3 \\
\LKtwo{} (ours) & 55.0 & \textbf{64.7} & \textbf{55.7} & \textbf{56.6} & \textbf{65.6} & \textbf{63.3} \\
\LKfour{} (ours) & \textbf{55.2} & 64.5 & 55.4 & 55.9 & 65.3 & 62.8 \\
\bottomrule
\end{tabular}
\caption{Accuracy (\%) with the cache at 10\% of the unmerged cache, the leftmost points of Fig.~\ref{fig:main}, on
LongVideoBench (LVB), MLVU and Video-MME (VMME). The most accurate compressed cache of each column is in bold.}
\label{tab:main}
\end{table}

\paragraph{Cache size.}
We measure the cache in the bytes it stores after the last frame (Table~\ref{tab:slot_size}), averaged over the videos
of a benchmark and relative to the unmerged cache. Methods are compared at 10, 30 and 50\%: each merging method is run
at several thresholds $\tau$, and the run nearest the target size is used.

\paragraph{Baselines.}
We compare with the two closed-form corrections of Sec.~\ref{sec:prelim}, C1 and C2~\cite{anonymous2026a},
which no training is required, and with two eviction methods, TOVA~\cite{Oren:EMNLP2024} and
InfiniPot-V~\cite{infinipotv}. TOVA keeps the tokens that the last query attends to most. InfiniPot-V selects
tokens by their temporal redundancy and the norm of their values, and we run it at its standard settings.

\paragraph{Training.}
\LKtwo{} and \LKfour{} are trained once for each MLLM, on 20 videos from the test split of LongVideoBench (18 for
training, 2 held out), and are used on all three benchmarks; none is trained on MLVU or Video-MME. We run the MLLM
without merging on these videos, record the keys, values and queries of every layer, and replay the merging at ten
thresholds $\tau$ between 0.50 and 0.80. Half of the training queries are question tokens and half are visual tokens
at an intermediate point of the video. Each layer is trained for 10{,}000 steps of 16 queries with AdamW (learning
rate $10^{-3}$, weight decay $10^{-4}$), a cosine schedule and gradient clipping at 1.

\subsubsection{Main results}
\label{sec:exp_main}

\begin{figure}[t]
\centering
\includegraphics[width=0.9\linewidth]{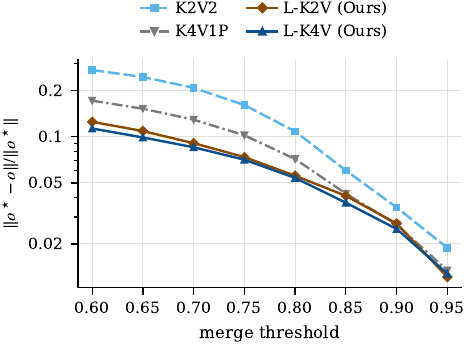}
\caption{Relative error of the attention output, $\|\tilde{o} - o^\star\| / \|o^\star\|$, against the merge threshold
$\tau$, for LLaVA-OneVision-7B on three videos of the validation split of LongVideoBench: the mean over the question
tokens, layers and heads.}
\label{fig:output_error}
\end{figure}

\begin{figure*}[t]
\centering
\includegraphics[width=\linewidth]{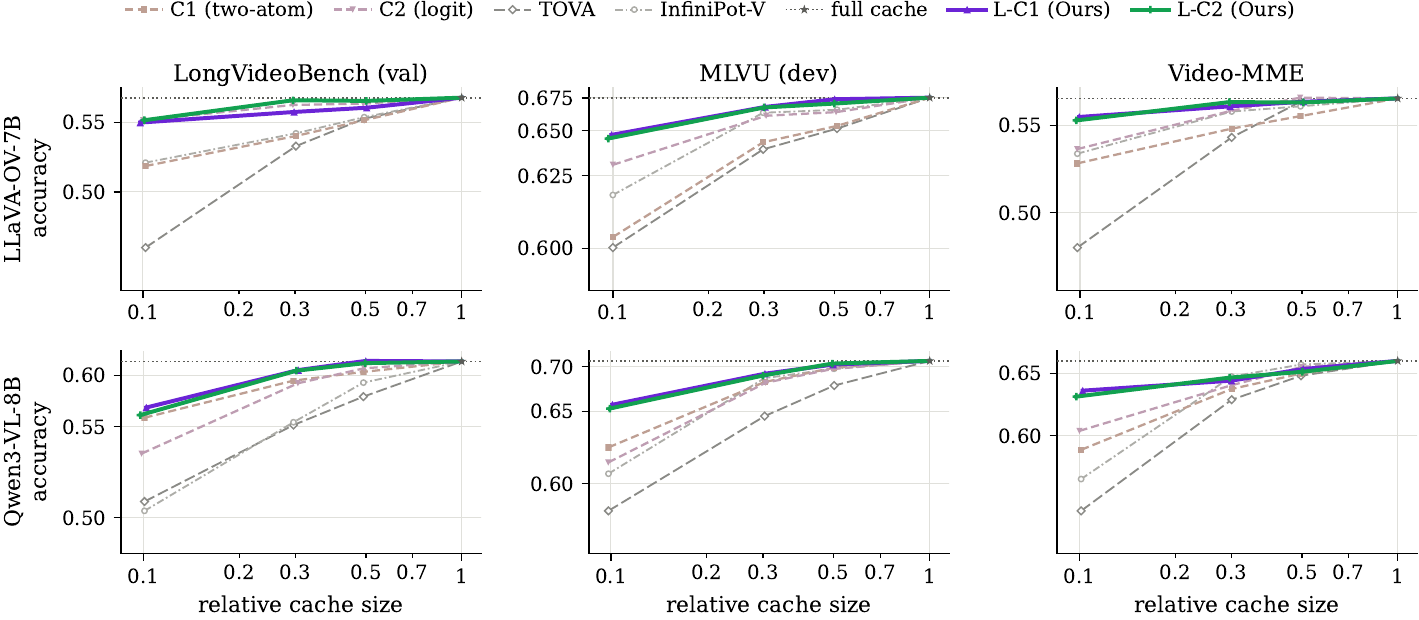}
\caption{Accuracy against cache size, relative to the unmerged cache, for LLaVA-OneVision-7B (top row) and
Qwen3-VL-8B (bottom row). Each method is run at 10, 30 and 50\% of the unmerged cache. The dotted line and the star mark the unmerged cache, where every curve ends. The
horizontal axis is logarithmic, and the vertical axis is stretched towards low accuracy.}
\label{fig:main}
\end{figure*}

\paragraph{Attention output error.}
Fig.~\ref{fig:output_error} measures how closely each method reproduces the attention output of the unmerged cache,
the target of our training (Eq.~\eqref{eq:loss}). For LLaVA-OneVision-7B on three videos of the validation split of
LongVideoBench, we compare the attention output of the question tokens on the merged cache with that on the
unmerged cache, in every layer and head, at merge thresholds $\tau$ from 0.60 to 0.95. At thresholds up to 0.90,
\LKfour{} has the lowest error, 0.113 at $\tau = 0.60$ against 0.172 for C2 and 0.273 for C1, and \LKtwo{},
0.125 at $\tau = 0.60$, is below both closed-form corrections up to 0.85. At 0.85 and above, where fewer tokens are
merged, the errors of C2, \LKtwo{} and \LKfour{} are within 0.006 of each other.

\paragraph{Accuracy.}
Fig.~\ref{fig:main} shows the accuracy of all methods against the cache size(10\%, 30\% and 50\%). On both MLLMs and all three
benchmarks, two of which are never seen in training, one of \LKtwo{} and \LKfour{} is the most accurate method at
almost every size. As the cache grows, every method approaches the unmerged cache, so at 50\% the methods are
within a few points of one another. They separate as the cache shrinks, and the 10\% cache, where the least is
kept, is where the methods differ most.

At 10\% (Table~\ref{tab:main}), one of our two methods is the most accurate on every MLLM and benchmark; on
LongVideoBench with LLaVA-OneVision-7B, \LKfour{} ties with C2. \LKtwo{} is 4.7 to 7.3 points above TOVA and 2.7
to 6.4 points above InfiniPot-V. It is 0.9 to 3.5 points above the better of the two closed-form corrections in five
of the six settings, and 0.2 points below it in the sixth, LongVideoBench with LLaVA-OneVision-7B. Its accuracy at
10\%, averaged over the two MLLMs and the three benchmarks, is 60.2\%; the same average is 57.7\% for the best
baseline, C2, and 63.6\% for the unmerged cache. With a tenth of the cache, \LKtwo{} keeps 91.6 to 97.0\% of the
accuracy of the unmerged cache. \LKtwo{} and \LKfour{} are within 0.3 points of each other on LLaVA-OneVision-7B,
and on Qwen3-VL-8B \LKtwo{} is 0.4 to 0.7 points higher. At 30 and 50\%, \LKtwo{} keeps at least 96.8\% and
98.0\% of the unmerged accuracy, and a baseline is ahead of both our methods in only three settings, all on
Video-MME, by at most 0.5 points.

These results hold across datasets. Both methods are trained once, on 20 videos from the test split of
LongVideoBench, and the same trained networks are evaluated on all three benchmarks: MLVU and Video-MME are never
seen in training, and no training video is in the validation split of LongVideoBench. The advantage is not smaller
on the unseen benchmarks. At 10\%, \LKtwo{} is 1.7 to 3.5 points above the best baseline on MLVU and Video-MME;
on LongVideoBench it is 0.9 points above the best baseline with Qwen3-VL-8B and 0.2 points below it with
LLaVA-OneVision-7B. We did not tune the choice of training data: the 20 videos were
drawn at random once.

\subsection{LLMs}
\label{sec:exp_llm}

To show the effectiveness of our method, we further evaluate our method in LLMs, where the tokens of a
long prompt are merged as the prompt is read and merging continues during generation.

\subsubsection{Setup}
\label{sec:exp_llm_setup}

\begin{figure*}[t]
\centering
\includegraphics[width=\linewidth]{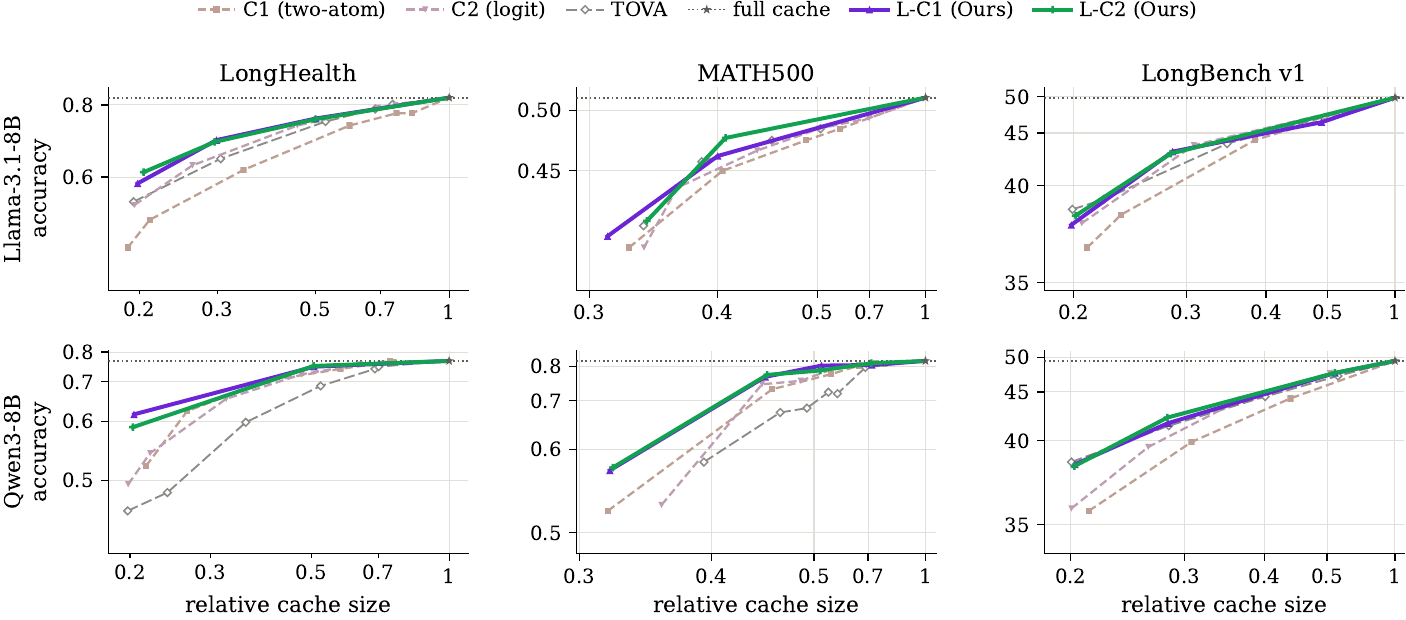}
\caption{Accuracy (LongBench v1: score) against cache size, relative to the unmerged cache, for Llama-3.1-8B-Instruct
(top row) and Qwen3-8B (bottom row). Each point is one merge threshold. The dotted line and the star mark the
unmerged cache, where every curve ends. The horizontal axis is logarithmic and, in the MATH-500 and LongBench
panels, compressed above 0.5; the vertical axis is stretched towards low accuracy.}
\label{fig:llm_main}
\end{figure*}

\paragraph{Models and benchmarks.}
We evaluate on Llama-3.1-8B-Instruct~\cite{llama3} and Qwen3-8B~\cite{qwen3}, the latter with thinking disabled,
and on three benchmarks. LongBench v1~\cite{longbench} has 16 English datasets of long-context question answering,
summarisation, few-shot learning, synthetic tasks and code completion (3,750 samples); we use its prompts and
metrics and report the mean of the 16 dataset scores. LongHealth~\cite{longhealth} has 400 multiple-choice
questions on the clinical records of 20 patients, and MATH-500~\cite{mathdataset} has 500 problems, for which the
model generates up to 2,048 tokens; for both we report accuracy. For Qwen3-8B, LongBench prompts of more than
31,500 tokens are truncated in the middle, as LongBench prescribes for models with a 32k context. For
Llama-3.1-8B-Instruct no prompt is truncated.

\paragraph{Merging.}
Tokens are merged by the same criterion as for video. A merge pass runs after every chunk of the prompt and of the
generated tokens; a chunk has 1,024 tokens on LongBench and LongHealth and 32 on MATH-500. The instruction that
precedes the context and a recent window of the newest tokens, 1,024 on LongBench and LongHealth and 256 on MATH-500,
are never merged.

\paragraph{Cache size.}
We measure the cache in the bytes it stores at the end of generation (Table~\ref{tab:slot_size}), summed over the
samples of a benchmark and divided by the bytes of an unmerged cache of all prompt and generated tokens; for LongBench
this is averaged over the 16 datasets. Methods are not matched at fixed sizes here: each is run at several thresholds
$\tau$, which covers caches from about 20\% to between 50 and 80\% of the unmerged one, and we compare the curves of
accuracy against size. On MATH-500 the instruction and the recent window are about a third of the tokens, which bounds
the smallest cache.

\paragraph{Baselines.}
We compare with C1, C2 and TOVA, as in Sec.~\ref{sec:exp_setup}. TOVA keeps the instruction and the recent
window, like the merging methods, and evicts after each chunk. 

\paragraph{Training.}
\LKtwo{} and \LKfour{} are trained once for each LLM and used on all three benchmarks; none is trained on LongHealth,
MATH-500 or a sample of LongBench. The 165 training prompts are built from the training splits of the sources of 15
LongBench datasets, 11 per dataset, in LongBench's format and lengths (MultiFieldQA has no training split); prompts
whose context or question occurs in LongBench are removed. We replay the merging at 15 thresholds $\tau$ between 0.65
and 1 and compute the loss on the queries of the last 1,024 tokens of a prompt. Each layer is trained for 5{,}000 steps.

\subsubsection{Main results}
\label{sec:exp_llm_main}

Fig.~\ref{fig:llm_main} shows the same comparison for the two LLMs. As for video, every method approaches the
unmerged cache as the cache grows, and the methods separate when the cache is small. At small and medium caches,
\LKtwo{} and \LKfour{} are the most accurate methods on LongHealth and, for Qwen3-8B, on MATH-500. On LongBench
and, for Llama-3.1-8B-Instruct, on MATH-500, all methods lie close together and ours are close to the best
baseline.

The gap is largest at the smallest caches, about 20\% of the unmerged one, on LongHealth. With
Llama-3.1-8B-Instruct, \LKfour{} reaches 61.0\% at 20.4\% of the cache, where TOVA and C2 have 55.5 and 55.0\%
at 19.4 and 19.5\%. With Qwen3-8B, \LKtwo{} reaches 61.5\% at 20.4\%, where the best baseline, C1, has 52.0\% at
21.7\%. On MATH-500 with Qwen3-8B, at about a third of the cache, \LKtwo{} and \LKfour{} reach 56.8 and 57.2\%,
against 52.0 and 52.6\% for C1 and C2, and TOVA needs a cache one fifth larger for 58.0\%; with
Llama-3.1-8B-Instruct the five methods are within one point of each other there. On LongBench, at 20\% of the
cache, the better of our two methods is within 0.4 points of TOVA, the best baseline, and 0.4 to 2.5 points above
the better closed-form correction.

The learned methods are also well above the closed-form corrections they start from. On LongHealth at about 20\%
of the cache, \LKtwo{} is 6.0 and 9.5 points above C1 for Llama-3.1-8B-Instruct and Qwen3-8B, and \LKfour{} is
6.0 and 9.3 points above C2. On MATH-500 with Qwen3-8B, they are 4.8 and 4.6 points above C1 and C2. On
LongBench the gain is smaller, 0.4 to 2.6 points.

\subsection{Ablation}
\label{sec:ablation}

\begin{table}[t]
\centering
\small
\setlength{\tabcolsep}{3pt}
\begin{tabular}{@{}lcccccc@{}}
\toprule
 & \multicolumn{3}{c}{\LKtwo{}} & \multicolumn{3}{c}{\LKfour{}} \\
\cmidrule(lr){2-4}\cmidrule(l){5-7}
Benchmark & Full & w/o $g$ & w/o VC & Full & w/o $g$ & w/o VC \\
\midrule
\multicolumn{7}{@{}l}{\textit{Llama-3.1-8B-Instruct}} \\
LongHealth & 58.8 & 52.5 & 59.8 & 61.0 & 55.3 & 60.3 \\
MATH-500 & 41.8 & 40.0 & 38.4 & 42.4 & 40.6 & 41.4 \\
LongBench v1 & 37.5 & 36.6 & 37.1 & 38.0 & 36.4 & 37.1 \\
\midrule
\multicolumn{7}{@{}l}{\textit{Qwen3-8B}} \\
LongHealth & 61.5 & 60.8 & 58.3 & 58.8 & 50.3 & 57.0 \\
MATH-500 & 56.8 & 63.0 & 51.2 & 57.2 & 51.8 & 52.8 \\
LongBench v1 & 38.2 & 38.4 & 36.3 & 38.1 & 36.4 & 36.4 \\
\bottomrule
\end{tabular}
\caption{Ablation of \LKtwo{} and \LKfour{} on the LLMs: accuracy (LongBench v1: score) at the smallest cache of
Fig.~\ref{fig:llm_main}, about 20\% of the unmerged cache on LongHealth and LongBench v1 and about 33\% on MATH-500.
w/o $g$: the learned residual is removed, so the score is the closed-form $s_0$ (not retrained). w/o VC: the value
correction is removed, so a merged slot returns its mean value (the score is retrained). Each variant is compared
with the full method at about the same cache size.}
\label{tab:ablation}
\end{table}

Table~\ref{tab:ablation} removes each of the two components of our methods on the LLMs, at the smallest cache of
Fig.~\ref{fig:llm_main}: the learned residual (w/o $g$; nothing is retrained) and the value correction (w/o VC; the
score is retrained). Each variant is run at a threshold that brings its cache within one percentage point of the full
method's, except for four runs on MATH-500 (up to 3.2 points).

Without the learned residual, the result is lower in ten of the twelve settings: by 6.3 and 5.8 points on
LongHealth with Llama-3.1-8B-Instruct, 8.5 points for \LKfour{} on LongHealth with Qwen3-8B, and 0.8 to 5.4
points in the other seven. It is higher in two, for \LKtwo{} with Qwen3-8B: by 6.2 points on MATH-500 and 0.1
on LongBench.

Without the value correction, the result is lower in eleven of the twelve settings, by 0.4 to 5.6 points; the
largest drops, 5.6 and 4.4 points, are on MATH-500 with Qwen3-8B. It is higher in one, \LKtwo{} on LongHealth with
Llama-3.1-8B-Instruct, by 1.0 points.

\subsection{Inference Speed}
\label{sec:speed}

\begin{table}[t]
\centering
\small
\begin{tabular}{@{}lcccc@{}}
\toprule
 & \multicolumn{2}{c}{Prefill (s)} & \multicolumn{2}{c}{Decode (ms/token)} \\
\cmidrule(lr){2-3}\cmidrule(l){4-5}
Method & 8k & 63k & 8k & 63k \\
\midrule
C1 & 0.392 & 4.75 & 8.20 & 8.72 \\
C2 & 0.369 & 4.07 & 7.99 & 8.34 \\
\LKtwo{} (ours) & 0.505 & 6.39 & 8.89 & 9.57 \\
\LKfour{} (ours) & 0.509 & 6.51 & 8.89 & 9.57 \\
\bottomrule
\end{tabular}
\caption{Prefill and per-token decoding time of Llama-3.1-8B-Instruct for prompts of 8k and 63k tokens.}
\label{tab:speed}
\end{table}

We time Llama-3.1-8B-Instruct at batch size 1 on one H100 GPU, on NarrativeQA prompts in LongBench's format truncated
to 8,000 and 63,000 tokens, generating 128 tokens, and report the median of 20 runs. Prefill time includes every merge
pass. C1 and C2 are run at the cache size of our methods, about 18\% and 11\% of the unmerged cache. Prefill
takes 29 to 60\% longer with \LKtwo{} and \LKfour{} than with C1 and C2, and decoding 8 to 15\% longer per token
(Table~\ref{tab:speed}).

\section{Limitations and future work}
\label{sec:limitations}

The score of a merged slot can be approximated better. The residual is predicted from what a slot stores, and for
slots that have absorbed many tokens the score is still not exact.

Our methods are slower than the closed-form corrections. With Llama-3.1-8B-Instruct, prefill takes 29 to 60\% longer
and decoding 8 to 15\% longer per token (Table~\ref{tab:speed}).

We also find that the attention output error is not a very reliable proxy for accuracy and sometimes low attention output error does not buy accuracy. Our networks are trained to
match the attention output of the unmerged cache, one layer at a time. For LLaVA-OneVision-7B on LongVideoBench,
\LKfour{} has the lowest attention output error, up to 35\% below that of C2 (Fig.~\ref{fig:output_error}),
but with a tenth of the cache its accuracy, 55.2\%, is the same as that of C2. A
more accurate score, and a training objective that follows the accuracy of the model more closely, are left for
future work.

\section{Conclusion}
\label{sec:conclusion}

We presented a method that corrects merged slots of the KV cache once they have absorbed more than two tokens, where
the closed-form corrections are no longer exact. For the score, a small network in each layer learns a residual on
top of the closed-form score correction. For the value correction, a slot returns its mean value plus a correction term, computed from a
low-rank factorisation of its value--key covariance that is updated as tokens are merged. The networks are trained on one dataset
to match the attention output of the unmerged cache, with the model frozen and no labels, and generalise to other datasets. On two MLLMs and
three long-video question-answering benchmarks, our method is more accurate than every merging and eviction
baseline when the cache is reduced to 10\% of its size, and it is also effective on LLM benchmarks. We hope that
this work encourages further study of what a merged slot should store and return, so that the KV cache stays
accurate at high compression.

{
    \small
    \bibliographystyle{ieeenat_fullname}
    \bibliography{main}
}

% Appendix
\clearpage
\appendix

\section{Training data}
\label{sec:supp_data}

The learned score is trained to reproduce the attention output of the unmerged cache (Eq.~\eqref{eq:loss}), so
training needs inputs but no labels. The data are made in two steps. First, we run the frozen model once over a
training input without merging and record the keys, values and queries of every layer. Second, we replay the merging
on the recorded keys and values at several thresholds $\tau$, on the same schedule as in evaluation, and store which
tokens each merged slot holds. We did not tune the thresholds at which the data are collected: each modality uses one
fixed set, given below. A training step draws one input and one threshold, rebuilds the merged cache of that
threshold, and compares the attention output of 16 recorded queries over it with their output over the unmerged
cache. Each layer is trained on its own, with AdamW (learning rate $10^{-3}$, weight decay $10^{-4}$), a cosine
schedule and gradient clipping at 1. No training input is used in evaluation.

\subsection{LLMs}
\label{sec:supp_data_llm}

\paragraph{A training set in the format of LongBench.}
LongBench~\cite{longbench} builds its samples from the test splits of existing datasets. We build a training set in
the same way from the training splits of the same datasets (Table~\ref{tab:lb_train}), following the construction
described in LongBench's appendix and the format of its samples: the same fields, separators, prompt templates,
numbers of in-context examples and class names, so that LongBench's templates and metrics apply unchanged.
Qasper, GovReport and QMSum are taken as released in SCROLLS~\cite{scrolls}. MultiFieldQA-en is LongBench's own
annotation and has no training split, which leaves 15 of the 16 English datasets. Where LongBench's construction cannot be repeated on a training split, we take the closest substitute. RepoBench-P has
no training split, and its rows are built from the training split of RepoBench-R, whose candidate snippets are the
ones RepoBench-P draws on. The files of LCC carry no next line to predict, so each file is cut after a random line,
and the next line (at least five characters, not a comment) is the answer. The Wikipedia articles of HotpotQA,
2WikiMultihopQA and MuSiQue and the paragraphs of PassageCount and PassageRetrieval-en are taken from the English
Wikipedia dump of 2023-11-01~\cite{wikipedia}. The summaries that serve as queries in PassageRetrieval-en are written by
Llama-3.1-8B-Instruct with greedy decoding, where LongBench used GPT-3.5-Turbo. Finally, 42 NarrativeQA documents
whose text is a different book from the one their summary describes are dropped.

\begin{table}[ht]
\centering
\small
\setlength{\tabcolsep}{4pt}
\begin{tabular}{@{}llrr@{}}
\toprule
Dataset & Built from & LB & Ours \\
\midrule
NarrativeQA & NarrativeQA~\cite{narrativeqa} & 31,379 & 35,977 \\
Qasper & Qasper~\cite{qasper} & 4,726 & 4,726 \\
HotpotQA & HotpotQA~\cite{hotpotqa} & 14,318 & 13,483 \\
2WikiMQA & 2WikiMultihopQA~\cite{twowikimqa} & 6,359 & 6,361 \\
MuSiQue & MuSiQue~\cite{musique} & 16,185 & 16,052 \\
GovReport & GovReport~\cite{govreport} & 8,751 & 8,782 \\
QMSum & QMSum~\cite{qmsum} & 13,002 & 11,996 \\
MultiNews & Multi-News~\cite{multinews} & 2,046 & 2,046 \\
TREC & TREC~\cite{trec} & 6,847 & 6,853 \\
TriviaQA & TriviaQA~\cite{triviaqa} & 11,813 & 11,833 \\
SAMSum & SAMSum~\cite{samsum} & 9,443 & 9,446 \\
PassageCount & Wikipedia~\cite{wikipedia} & 15,458 & 15,474 \\
PassageRetr.-en & Wikipedia~\cite{wikipedia} & 12,495 & 12,495 \\
LCC & LCC~\cite{longcoder} & 2,285 & 2,285 \\
RepoBench-P & RepoBench-R~\cite{repobench} & 9,201 & 9,205 \\
\bottomrule
\end{tabular}
\caption{The training set of the LLMs: the training split each dataset is built from, and the median prompt length in
tokens of Llama-3.1-8B-Instruct in LongBench (LB) and in our set (Ours).}
\label{tab:lb_train}
\end{table}

\paragraph{Length and overlap.}
The rows are matched in length to LongBench's samples of the same dataset, counted in tokens of the templated prompt
with the tokenizer of Llama-3.1-8B-Instruct. Rows outside the length range of LongBench's samples are dropped, and the
rest are drawn in equal numbers from the ten length deciles of LongBench's samples, up to 1,000 rows a dataset and
15,000 in all. Table~\ref{tab:lb_train} compares the median lengths. Rows whose context or question occurs in a
LongBench sample are removed.

\paragraph{Training prompts.}
Recording a prompt at all thresholds takes about 0.5\,MB a token, so we train on 165 prompts from this set, 11 per
dataset. Only rows of at least 2,048 tokens are drawn, since the queries are the last 1,024 tokens of a prompt and
only the tokens before them are merged. To cover each dataset's range of lengths, its rows are sorted by length and
split into 11 bins of equal size, and one row is drawn at random from each bin, with one fixed seed. The 165 prompts
have 1.93M tokens for Llama-3.1-8B-Instruct, from 2,051 to 63,631 tokens each. Four more prompts, the unselected row
nearest the median length of Qasper, HotpotQA, GovReport and RepoBench-P, are held out to monitor training; they are
not used to choose a model, and the model after the last step is kept. Qwen3-8B is trained on the same prompts, built
with its own chat template and cut in the middle to 31,500 tokens as in its evaluation, 1.87M tokens in all.

\paragraph{Recording and replay.}
Each prompt is built as an evaluation sample, with LongBench's template and the chat template of the LLM (for
Qwen3-8B without thinking), and the instruction before the context is never merged, as in evaluation. One forward pass
over the prompt without merging records the keys, values and queries of every layer. The merging is replayed at 15
thresholds, $\tau = 0.65, 0.675, \dots, 1$, on the schedule of Sec.~\ref{sec:exp_llm_setup}: the prompt enters in chunks
of 1,024 tokens, a merge pass follows each chunk, and the newest 1,024 tokens are never merged. The recorded data take
about 1\,TB for each LLM.

\paragraph{Training steps.}
A step draws, uniformly, one pair of a training prompt and a threshold at which the prompt has a merged slot, and 16
query positions among the last 1,024 tokens of the prompt. These queries attend to the merged slots and the unmerged
tokens before them, as the newest tokens do in evaluation. Each layer is trained for 5,000 steps, and the layers are
trained independently: 32 for Llama-3.1-8B-Instruct and 36 for Qwen3-8B.

\subsection{MLLMs}
\label{sec:supp_data_mllm}

\paragraph{Training videos.}
We take the training videos from the test split of LongVideoBench~\cite{longvideobench}, whose answers are not
released and which shares no video with the validation split we evaluate on. We draw 20 videos at random, with one
fixed seed, five from each of its four duration groups (8--15\,s, 15--60\,s, 180--600\,s and 900--3,600\,s); the 753
videos of the validation split fall into these groups in about equal numbers (186, 172, 207 and 188). Each video is
used with its first question. The videos last from 10\,s to 34\,min. 18 are used for training, and 2, both from the
180--600\,s group, are held out to monitor training. The answers are not used.

\paragraph{Recording and replay.}
The prompt of a video is the one used in evaluation: the text before the video, the frames, sampled as in
Sec.~\ref{sec:exp_setup} (0.5\,fps, at most 64 frames), and the question, ending where the answer starts. One forward
pass over the whole prompt records the keys, values and queries of every layer of the language model. The merging is
replayed at ten thresholds, $\tau = 0.50, 0.533, \dots, 0.80$, on the streaming schedule of the evaluation: the cache
grows by one frame for LLaVA-OneVision-7B and by two for Qwen3-VL-8B, whose visual tokens each cover two frames, and a
merge pass over all visual tokens follows each step. There is no recent window, and text tokens are never merged,
including those between frames (the timestamps and the vision start and end tokens of Qwen3-VL-8B) and those after
the last frame. Besides the cache after the last frame, the replay stores the cache as it is when each of up to eight
frames arrives: for a video of 64 frames, one frame in each eighth of the video, and for a shorter one, frames spread
evenly from its fourth frame on. The recorded data take 45\,GB for LLaVA-OneVision-7B and 69\,GB for Qwen3-VL-8B.

\paragraph{Training steps.}
A step draws one pair of a training video and a threshold. With probability 0.5, its queries are 16 visual tokens of
one of the stored frames, over the cache as it was when that frame arrived; these are queries of the video while it
streams in. Otherwise, they are 16 tokens of the question, among the tokens after the last frame and at most the last
196 tokens of the prompt, over the cache after the last frame; these are the queries that produce the answer. Each
layer is trained for 10,000 steps, and the layers are trained independently: 28 for LLaVA-OneVision-7B and 36 for
Qwen3-VL-8B.

\section{Video results at all cache sizes}
\label{sec:supp_sizes_video}

\begin{table}[ht]
\centering
\small
\setlength{\tabcolsep}{2.8pt}
\begin{tabular}{@{}lcccccc@{}}
\toprule
 & \multicolumn{3}{c}{LLaVA-OneVision-7B} & \multicolumn{3}{c}{Qwen3-VL-8B} \\
\cmidrule(lr){2-4}\cmidrule(l){5-7}
Method & LVB & MLVU & VMME & LVB & MLVU & VMME \\
\midrule
Full cache & 57.6 & 67.5 & 57.4 & 61.8 & 70.8 & 66.3 \\
\midrule
\multicolumn{7}{@{}l}{\textit{10\% of the unmerged cache}} \\
TOVA & 47.6 & 60.0 & 48.8 & 50.6 & 58.8 & 56.6 \\
InfiniPot-V & 51.8 & 61.7 & 53.0 & 50.3 & 60.5 & 57.8 \\
C1 & 51.5 & 60.3 & 52.4 & 55.7 & 62.1 & 59.2 \\
C2 & \textbf{55.2} & 63.0 & 53.3 & 53.1 & 61.2 & 60.3 \\
\LKtwo{} (ours) & 55.0 & \textbf{64.7} & \textbf{55.7} & \textbf{56.6} & \textbf{65.6} & \textbf{63.3} \\
\LKfour{} (ours) & \textbf{55.2} & 64.5 & 55.4 & 55.9 & 65.3 & 62.8 \\
\midrule
\multicolumn{7}{@{}l}{\textit{30\% of the unmerged cache}} \\
TOVA & 53.0 & 63.8 & 54.1 & 55.1 & 64.6 & 62.6 \\
InfiniPot-V & 54.0 & 66.3 & 56.2 & 55.3 & 68.5 & \textbf{64.7} \\
C1 & 53.8 & 64.3 & 54.7 & 59.4 & 68.1 & 63.5 \\
C2 & 56.8 & 66.1 & 56.2 & 59.1 & 68.0 & 63.8 \\
\LKtwo{} (ours) & 56.0 & \textbf{66.7} & 56.7 & \textbf{60.7} & \textbf{69.1} & 64.3 \\
\LKfour{} (ours) & \textbf{57.3} & \textbf{66.7} & \textbf{57.1} & 60.6 & 68.9 & 64.6 \\
\midrule
\multicolumn{7}{@{}l}{\textit{50\% of the unmerged cache}} \\
TOVA & 55.3 & 65.1 & 57.1 & 57.7 & 67.7 & 64.7 \\
InfiniPot-V & 55.5 & 66.5 & 56.7 & 59.2 & 69.7 & \textbf{65.9} \\
C1 & 55.2 & 65.3 & 55.8 & 60.4 & 69.9 & 65.0 \\
C2 & 56.9 & 66.3 & \textbf{57.5} & 60.9 & 69.7 & 65.7 \\
\LKtwo{} (ours) & 56.5 & \textbf{67.4} & 57.1 & \textbf{61.9} & 70.3 & 65.4 \\
\LKfour{} (ours) & \textbf{57.2} & 67.0 & 57.0 & 61.6 & \textbf{70.4} & 65.1 \\
\bottomrule
\end{tabular}
\caption{Accuracy (\%) of every method at 10, 30 and 50\% of the unmerged cache, the points of Fig.~\ref{fig:main},
on LongVideoBench (LVB), MLVU and Video-MME (VMME). The rows at 10\% are those of Table~\ref{tab:main}. The most
accurate compressed cache of each column and size is in bold.}
\label{tab:sizes_video}
\end{table}

Table~\ref{tab:sizes_video} lists the accuracy of every method at the three cache sizes of Fig.~\ref{fig:main}. One
of \LKtwo{} and \LKfour{} is the most accurate compressed cache in all six columns at 10\%, in five at 30\% and in
four at 50\%. The exceptions are InfiniPot-V on Video-MME with Qwen3-VL-8B at 30 and 50\%, and C2 on Video-MME with
LLaVA-OneVision-7B at 50\%.

\section{Ablation on video}
\label{sec:supp_ablation_video}

\begin{table}[ht]
\centering
\small
\setlength{\tabcolsep}{3pt}
\begin{tabular}{@{}lcccccc@{}}
\toprule
 & \multicolumn{3}{c}{\LKtwo{}} & \multicolumn{3}{c}{\LKfour{}} \\
\cmidrule(lr){2-4}\cmidrule(l){5-7}
Benchmark & Full & w/o $g$ & w/o VC & Full & w/o $g$ & w/o VC \\
\midrule
\multicolumn{7}{@{}l}{\textit{LLaVA-OneVision-7B}} \\
LVB & 55.0 & 51.9 & 54.6 & 55.2 & 55.7 & 54.5 \\
MLVU & 64.7 & 64.2 & 62.3 & 64.5 & 64.2 & 62.0 \\
VMME & 55.7 & 55.9 & 53.7 & 55.4 & 54.7 & 53.3 \\
\midrule
\multicolumn{7}{@{}l}{\textit{Qwen3-VL-8B}} \\
LVB & 56.6 & 56.8 & 53.9 & 55.9 & 52.8 & 53.0 \\
MLVU & 65.6 & 64.8 & 62.0 & 65.3 & 62.3 & 62.0 \\
VMME & 63.3 & 63.1 & 60.1 & 62.8 & 61.3 & 59.1 \\
\bottomrule
\end{tabular}
\caption{Ablation of \LKtwo{} and \LKfour{} on the MLLMs: accuracy (\%) at 10\% of the unmerged cache, the setting
of Table~\ref{tab:main}, on LongVideoBench (LVB), MLVU and Video-MME (VMME). w/o $g$ and w/o VC as in
Table~\ref{tab:ablation}. w/o $g$ is run at 9.8 to 10.2\% of the
unmerged cache; w/o VC is run at the threshold of the full method, and its cache is 7.0 to 7.5\%.}
\label{tab:ablation_video}
\end{table}

Table~\ref{tab:ablation_video} repeats the ablation of Sec.~\ref{sec:ablation} on the MLLMs, at 10\% of the
unmerged cache. w/o $g$ is run at a threshold that brings its cache to 9.8 to 10.2\% of the unmerged one. w/o VC
is run at the same threshold as the full method; its slots then store no factors (Table~\ref{tab:slot_size}), so its
cache is smaller, 7.0 to 7.5\%.

Without the learned residual, the accuracy is lower in nine of the twelve settings, by 0.2 to 3.1 points. The largest
drops are 3.1 points for \LKtwo{} on LongVideoBench with LLaVA-OneVision-7B, and 3.1, 3.0 and 1.5 points for
\LKfour{} on LongVideoBench, MLVU and Video-MME with Qwen3-VL-8B. It is higher in three, by 0.2 to 0.5 points.

Without the value correction, the accuracy is lower in all twelve settings, by 0.4 to 3.7 points, at a cache of 7.0
to 7.5\% instead of 10\%.

\end{document}